%% file: main.tex
\documentclass[11pt]{article}
\usepackage[letterpaper,margin=1in]{geometry}
\usepackage[font=small,labelfont=bf]{caption}
\usepackage[round,authoryear]{natbib}
\usepackage{times}
\usepackage{latexsym}
\usepackage[T1]{fontenc}
\usepackage[utf8]{inputenc}
\usepackage{microtype}
\usepackage{inconsolata}
\usepackage{xcolor}
\input{preamble}
\definecolor{linkblue}{HTML}{185984}
\usepackage[colorlinks=true,allcolors=linkblue,breaklinks=true]{hyperref}
\hypersetup{pdftitle={\papertitle},pdfauthor={Wenhao Zhang, Zhongliang Zhou, Shiyuan Zhang, Pinqiao Wang, Lehan Yang, Tianlong Wang, Yiqing Yang, Daiqing Qi, Yi Ping, John Kang, Sheng Li}}
\let\fullfigure\figure
\let\endfullfigure\endfigure
\renewenvironment{figure}[1][tbp]
  {\fullfigure[#1]\centering\begin{minipage}{0.62\textwidth}}
  {\end{minipage}\endfullfigure}
\DeclareMathSizes{7.5}{7}{5}{5}
\AddToHook{env/table*/begin}{\renewcommand{\scriptsize}{\fontsize{7.5}{9.2}\selectfont}}
\usepackage[capitalize]{cleveref}
\crefname{section}{Section}{Sections}
\Crefname{section}{Section}{Sections}
\Crefname{table}{Table}{Tables}
\crefname{table}{Table}{Tables}
\crefname{figure}{Figure}{Figures}
\Crefname{figure}{Figure}{Figures}
\crefname{equation}{Eq.}{Eqs.}
\crefname{proposition}{Prop.}{Props.}
\Crefname{proposition}{Proposition}{Propositions}
\newcommand{\fitcol}[1]{\resizebox{\ifdim\width>\columnwidth\columnwidth\else\width\fi}{!}{#1}}
\newcommand{\projectpage}{\href{https://countersign-lab.silly-hake-1405.chatgpt.site/}{Project page and video}}
\title{Trust, but Countersign:\\Building the Laboratory Around Pathology Agents}
\date{}
\author{%
  \normalsize\bfseries Wenhao Zhang\textsuperscript{1}\quad Zhongliang Zhou\textsuperscript{2}\quad Shiyuan Zhang\textsuperscript{1}\quad Pinqiao Wang\textsuperscript{1}\\
  \normalsize\bfseries Lehan Yang\textsuperscript{1}\quad Tianlong Wang\textsuperscript{1}\quad Yiqing Yang\textsuperscript{1}\quad Daiqing Qi\textsuperscript{1}\\
  \normalsize\bfseries Yi Ping\textsuperscript{1}\quad John Kang\textsuperscript{2}\quad Sheng Li\textsuperscript{1}\\[2pt]
  \normalsize\normalfont\textsuperscript{1}University of Virginia\qquad \textsuperscript{2}Merck\\
  \small\normalfont\href{mailto:bdu8us@virginia.edu}{\texttt{bdu8us@virginia.edu}}%
}
\makeatletter
\renewcommand{\maketitle}{%
  \par\begingroup\centering
  \hrule height 1.25pt\vspace{9pt}
  {\fontsize{19}{23}\selectfont\bfseries\@title\par}
  \vspace{8pt}\hrule height .5pt\vspace{7pt}
  {\sffamily\small\projectpage\par}\vspace{10pt}
  {\renewcommand{\arraystretch}{1.14}\begin{tabular}{c}\@author\end{tabular}\par}
  \vspace{8pt}\endgroup}
\makeatother
\renewenvironment{abstract}
  {\par\vspace{7pt}{\centering\large\bfseries Abstract\par}\vspace{2pt}%
   \begin{list}{}{\setlength{\leftmargin}{1.6em}\setlength{\rightmargin}{1.6em}}\item\relax\small}
  {\end{list}}
\begin{document}
\maketitle
\input{sec/0_abstract}
\input{sec/1_intro}
\input{sec/1b_related}
\input{sec/2_method}
\input{sec/3_experiments}
\input{sec/3b_discussion}
\input{sec/4_conclusion}
\FloatBarrier
\input{sec/5_limitations}
\bibliography{refs_compact}
\end{document}

%% file: preamble.tex
\usepackage{graphicx}
\usepackage{amsmath,amssymb}
\usepackage{amsthm}
\newtheorem{proposition}{Proposition}
\usepackage{booktabs,array,multirow}
\usepackage{xspace}
\usepackage{enumitem}
\usepackage{algorithm}
\usepackage{algpseudocode}
\usepackage{longtable}
\usepackage{colortbl}
\input{numbers}
\makeatletter
\def\val@dd{--}
\def\val@sign#1#2\@nil{\ifx-#1\ensuremath{-}#2\else#1#2\fi}
\DeclareRobustCommand{\val}[1]{\@ifundefined{val@#1}{\textbf{??}}{\expandafter\let\expandafter\val@cur\csname val@#1\endcsname\ifx\val@cur\val@dd--\else\expandafter\val@sign\val@cur\@nil\fi}}
\makeatother
\newcommand{\slidetwin}{SlideTwin\xspace}
\newcommand{\harness}{Countersign\xspace}
\usepackage{placeins}
\usepackage{pifont}
\newcommand{\papertitle}{Trust, but Countersign: Building the Laboratory Around Pathology Agents}

%% file: numbers.tex
\expandafter\def\csname val@a3_lingshu32b_cpv_l2\endcsname{44.3}
\expandafter\def\csname val@a3_lingshu32b_mpqexpert_l2\endcsname{54.7}
\expandafter\def\csname val@a3_lingshu32b_mpqgtex_l2\endcsname{50.0}
\expandafter\def\csname val@a3_lingshu32b_mpqsb_l2\endcsname{52.3}
\expandafter\def\csname val@a3_lingshu32b_mpqtcga_l2\endcsname{25.4}
\expandafter\def\csname val@a3_lingshu32b_sbt_l2\endcsname{54.9}
\expandafter\def\csname val@a3_lingshu32b_wsv_l2\endcsname{48.7}
\expandafter\def\csname val@a3_medgemma154b_cpv_l2\endcsname{31.6}
\expandafter\def\csname val@a3_medgemma154b_mpqexpert_l2\endcsname{32.0}
\expandafter\def\csname val@a3_medgemma154b_mpqgtex_l2\endcsname{9.3}
\expandafter\def\csname val@a3_medgemma154b_mpqsb_l2\endcsname{32.5}
\expandafter\def\csname val@a3_medgemma154b_mpqtcga_l2\endcsname{4.9}
\expandafter\def\csname val@a3_medgemma154b_sbt_l2\endcsname{40.7}
\expandafter\def\csname val@a3_medgemma154b_wsv_l2\endcsname{33.4}
\expandafter\def\csname val@a3_pathor17b_cpv_l2\endcsname{44.3}
\expandafter\def\csname val@a3_pathor17b_mpqexpert_l2\endcsname{41.4}
\expandafter\def\csname val@a3_pathor17b_mpqgtex_l2\endcsname{29.2}
\expandafter\def\csname val@a3_pathor17b_mpqsb_l2\endcsname{52.3}
\expandafter\def\csname val@a3_pathor17b_mpqtcga_l2\endcsname{5.0}
\expandafter\def\csname val@a3_pathor17b_sbt_l2\endcsname{56.3}
\expandafter\def\csname val@a3_pathor17b_wsv_l2\endcsname{34.8}
\expandafter\def\csname val@abl_rv_bal\endcsname{63.7}
\expandafter\def\csname val@appA_wsv_pathagent_strict\endcsname{49.7}
\expandafter\def\csname val@b23_pathnav_cpv\endcsname{43.0}
\expandafter\def\csname val@b23_pathnav_expert\endcsname{45.3}
\expandafter\def\csname val@b23_pathnav_gtex\endcsname{32.9}
\expandafter\def\csname val@b23_pathnav_panda\endcsname{18.2}
\expandafter\def\csname val@b23_pathnav_sb\endcsname{56.9}
\expandafter\def\csname val@b23_pathnav_sbt\endcsname{56.0}
\expandafter\def\csname val@b23_pathnav_tcga\endcsname{9.6}
\expandafter\def\csname val@b23_pathnav_wsv\endcsname{47.3}
\expandafter\def\csname val@b23_wsillava_cpv\endcsname{49.4}
\expandafter\def\csname val@b23_wsillava_expert\endcsname{40.6}
\expandafter\def\csname val@b23_wsillava_gtex\endcsname{17.9}
\expandafter\def\csname val@b23_wsillava_panda\endcsname{17.3}
\expandafter\def\csname val@b23_wsillava_sb\endcsname{66.0}
\expandafter\def\csname val@b23_wsillava_sbt\endcsname{63.1}
\expandafter\def\csname val@b23_wsillava_tcga\endcsname{14.3}
\expandafter\def\csname val@b23_wsillava_wsv\endcsname{54.3}
\expandafter\def\csname val@bench_std_npairs\endcsname{56}
\expandafter\def\csname val@bench_std_npos\endcsname{49}
\expandafter\def\csname val@cl_a_bal\endcsname{81.8}
\expandafter\def\csname val@cl_n\endcsname{88}
\expandafter\def\csname val@cl_ref_a_bal\endcsname{49.8}
\expandafter\def\csname val@cl_ref_rv_bal\endcsname{65.4}
\expandafter\def\csname val@cl_rv_bal\endcsname{88.6}
\expandafter\def\csname val@cpv_histoselect_acc\endcsname{44.3}
\expandafter\def\csname val@cpv_slidechat_acc\endcsname{50.6}
\expandafter\def\csname val@ct_ms_a_bal\endcsname{74.0}
\expandafter\def\csname val@ct_ms_rv_bal\endcsname{90.4}
\expandafter\def\csname val@ct_q27_a_bal\endcsname{82.4}
\expandafter\def\csname val@ct_q27_rv_bal\endcsname{90.0}
\expandafter\def\csname val@ct_q9_a_bal\endcsname{78.0}
\expandafter\def\csname val@ct_q9_rv_bal\endcsname{89.6}
\expandafter\def\csname val@fig3_alone_cov_med\endcsname{1.6}
\expandafter\def\csname val@jw_R_hold\endcsname{12}
\expandafter\def\csname val@jw_R_rise_hi\endcsname{2.5}
\expandafter\def\csname val@jw_R_rise_lo\endcsname{0.6}
\expandafter\def\csname val@jw_R_tested\endcsname{15}
\expandafter\def\csname val@m1_B_itc\endcsname{72.3}
\expandafter\def\csname val@m1_B_macro\endcsname{3.8}
\expandafter\def\csname val@m1_B_micro\endcsname{17.9}
\expandafter\def\csname val@m1_yield\endcsname{75.0}
\expandafter\def\csname val@mt_fc_macro_rate\endcsname{0.0}
\expandafter\def\csname val@mt_fc_micro\endcsname{5}
\expandafter\def\csname val@mt_fc_micro_rate\endcsname{12.2}
\expandafter\def\csname val@mt_fc_micro_up\endcsname{23.9}
\expandafter\def\csname val@mt_fw\endcsname{3.8}
\expandafter\def\csname val@mt_n_macro\endcsname{106}
\expandafter\def\csname val@mt_n_micro\endcsname{41}
\expandafter\def\csname val@mt_n_negative\endcsname{315}
\expandafter\def\csname val@mt_yield\endcsname{74.3}
\expandafter\def\csname val@own_reg_own\endcsname{56.9}
\expandafter\def\csname val@own_reg_up_own\endcsname{7.6}
\expandafter\def\csname val@pm_lingshui8b_cpv_l2\endcsname{29.1}
\expandafter\def\csname val@pm_lingshui8b_mpqexpert_l2\endcsname{39.1}
\expandafter\def\csname val@pm_lingshui8b_mpqgtex_l2\endcsname{7.2}
\expandafter\def\csname val@pm_lingshui8b_mpqsb_l2\endcsname{45.2}
\expandafter\def\csname val@pm_lingshui8b_mpqtcga_l2\endcsname{2.1}
\expandafter\def\csname val@pm_lingshui8b_sbt_l2\endcsname{48.9}
\expandafter\def\csname val@pm_lingshui8b_wsv_l2\endcsname{47.9}
\expandafter\def\csname val@pm_minicpmv4735ba3b_cpv_l2\endcsname{46.8}
\expandafter\def\csname val@pm_minicpmv4735ba3b_mpqexpert_l2\endcsname{61.7}
\expandafter\def\csname val@pm_minicpmv4735ba3b_mpqgtex_l2\endcsname{44.1}
\expandafter\def\csname val@pm_minicpmv4735ba3b_mpqsb_l2\endcsname{52.8}
\expandafter\def\csname val@pm_minicpmv4735ba3b_mpqtcga_l2\endcsname{20.0}
\expandafter\def\csname val@pm_minicpmv4735ba3b_sbt_l2\endcsname{58.6}
\expandafter\def\csname val@pm_minicpmv4735ba3b_wsv_l2\endcsname{47.9}
\expandafter\def\csname val@pm_qwen3827b_cpv_l2\endcsname{44.3}
\expandafter\def\csname val@pm_qwen3827b_mpqexpert_l2\endcsname{59.4}
\expandafter\def\csname val@pm_qwen3827b_mpqgtex_l2\endcsname{49.6}
\expandafter\def\csname val@pm_qwen3827b_mpqsb_l2\endcsname{55.8}
\expandafter\def\csname val@pm_qwen3827b_mpqtcga_l2\endcsname{21.9}
\expandafter\def\csname val@pm_qwen3827b_sbt_l2\endcsname{59.7}
\expandafter\def\csname val@pm_qwen3827b_wsv_l2\endcsname{45.5}
\expandafter\def\csname val@pm_qwen38flashnext_cpv_l2\endcsname{58.2}
\expandafter\def\csname val@pm_qwen38flashnext_mpqexpert_l2\endcsname{64.8}
\expandafter\def\csname val@pm_qwen38flashnext_mpqgtex_l2\endcsname{66.1}
\expandafter\def\csname val@pm_qwen38flashnext_mpqsb_l2\endcsname{61.4}
\expandafter\def\csname val@pm_qwen38flashnext_mpqtcga_l2\endcsname{41.2}
\expandafter\def\csname val@pm_qwen38flashnext_sbt_l2\endcsname{66.0}
\expandafter\def\csname val@pm_qwen38flashnext_wsv_l2\endcsname{48.4}
\expandafter\def\csname val@pub_beacongpt5_expert\endcsname{53.1}
\expandafter\def\csname val@pub_beacongpt5_gtex\endcsname{65.3}
\expandafter\def\csname val@pub_beacongpt5_panda\endcsname{17.5}
\expandafter\def\csname val@pub_beacongpt5_sb\endcsname{58.9}
\expandafter\def\csname val@pub_beacongpt5_tcga\endcsname{22.9}
\expandafter\def\csname val@pub_beaconpathor17b_expert\endcsname{46.1}
\expandafter\def\csname val@pub_beaconpathor17b_gtex\endcsname{48.9}
\expandafter\def\csname val@pub_beaconpathor17b_panda\endcsname{22.3}
\expandafter\def\csname val@pub_beaconpathor17b_sb\endcsname{55.8}
\expandafter\def\csname val@pub_beaconpathor17b_tcga\endcsname{15.3}
\expandafter\def\csname val@pub_giantgpt55runs_expert\endcsname{62.5}
\expandafter\def\csname val@pub_giantgpt55runs_gtex\endcsname{60.5}
\expandafter\def\csname val@pub_giantgpt55runs_panda\endcsname{25.6}
\expandafter\def\csname val@pub_giantgpt55runs_sb\endcsname{58.5}
\expandafter\def\csname val@pub_giantgpt55runs_tcga\endcsname{29.3}
\expandafter\def\csname val@pub_pathagent_expert\endcsname{44.5}
\expandafter\def\csname val@pub_pathagent_gtex\endcsname{38.9}
\expandafter\def\csname val@pub_pathagent_panda\endcsname{19.2}
\expandafter\def\csname val@pub_pathagent_sb\endcsname{49.5}
\expandafter\def\csname val@pub_pathagent_tcga\endcsname{9.3}
\expandafter\def\csname val@pub_slidechat_expert\endcsname{37.5}
\expandafter\def\csname val@pub_slidechat_gtex\endcsname{4.7}
\expandafter\def\csname val@pub_slidechat_panda\endcsname{17.0}
\expandafter\def\csname val@pub_slidechat_sb\endcsname{70.5}
\expandafter\def\csname val@pub_slidechat_tcga\endcsname{3.3}
\expandafter\def\csname val@r14_wit_dev_up\endcsname{4.8}
\expandafter\def\csname val@r17_flip_rw\endcsname{151}
\expandafter\def\csname val@r17_flip_wr\endcsname{938}
\expandafter\def\csname val@r9_et_test_yield\endcsname{32.7}
\expandafter\def\csname val@r9_fullgrid_fw\endcsname{6.3}
\expandafter\def\csname val@r9_mr_h05_micro\endcsname{9.5}
\expandafter\def\csname val@r9_mr_o95_micro\endcsname{29.5}
\expandafter\def\csname val@rr_beacon_cpv\endcsname{36.7}
\expandafter\def\csname val@rr_beacon_sbt\endcsname{48.1}
\expandafter\def\csname val@rr_histoselect_expert\endcsname{41.4}
\expandafter\def\csname val@rr_histoselect_gtex\endcsname{5.2}
\expandafter\def\csname val@rr_histoselect_panda\endcsname{16.7}
\expandafter\def\csname val@rr_histoselect_sb\endcsname{68.0}
\expandafter\def\csname val@rr_histoselect_tcga\endcsname{5.9}
\expandafter\def\csname val@rr_pathagent_cpv\endcsname{26.6}
\expandafter\def\csname val@rr_pathagent_sbt\endcsname{58.6}
\expandafter\def\csname val@sbt_histoselect_acc\endcsname{67.5}
\expandafter\def\csname val@sbt_slidechat_acc\endcsname{70.5}
\expandafter\def\csname val@sg_all_cs_hi\endcsname{97}
\expandafter\def\csname val@sg_all_cs_lo\endcsname{88}
\expandafter\def\csname val@sg_c17_bal_hi\endcsname{86.8}
\expandafter\def\csname val@sg_c17_bal_lo\endcsname{28.5}
\expandafter\def\csname val@sr_abl_a_bal\endcsname{49.3}
\expandafter\def\csname val@sr_abl_a_cert\endcsname{0.0}
\expandafter\def\csname val@sr_abl_a_ref\endcsname{1.4}
\expandafter\def\csname val@sr_abl_a_wit\endcsname{6.9}
\expandafter\def\csname val@sr_abl_g_bal\endcsname{52.8}
\expandafter\def\csname val@sr_abl_g_cert\endcsname{0.0}
\expandafter\def\csname val@sr_abl_g_ref\endcsname{14.1}
\expandafter\def\csname val@sr_abl_g_wit\endcsname{89.0}
\expandafter\def\csname val@sr_abl_l_bal\endcsname{54.1}
\expandafter\def\csname val@sr_abl_l_cert\endcsname{73.2}
\expandafter\def\csname val@sr_abl_l_ref\endcsname{63.2}
\expandafter\def\csname val@sr_abl_l_wit\endcsname{77.8}
\expandafter\def\csname val@sr_abl_n_bal\endcsname{49.7}
\expandafter\def\csname val@sr_abl_n_cert\endcsname{16.4}
\expandafter\def\csname val@sr_abl_n_ref\endcsname{11.9}
\expandafter\def\csname val@sr_abl_n_wit\endcsname{0.0}
\expandafter\def\csname val@sr_abl_rk_bal\endcsname{50.9}
\expandafter\def\csname val@sr_abl_rk_cert\endcsname{19.3}
\expandafter\def\csname val@sr_abl_rk_ref\endcsname{16.4}
\expandafter\def\csname val@sr_abl_rk_wit\endcsname{32.8}
\expandafter\def\csname val@sr_abl_rv_bal\endcsname{63.7}
\expandafter\def\csname val@sr_abl_rv_cert\endcsname{79.5}
\expandafter\def\csname val@sr_abl_rv_ref\endcsname{63.0}
\expandafter\def\csname val@sr_abl_rv_wit\endcsname{76.1}
\expandafter\def\csname val@sr_cert_right\endcsname{99.0}
\expandafter\def\csname val@sr_cl_a_csshare\endcsname{1.1}
\expandafter\def\csname val@sr_cl_ref_a_csshare\endcsname{0.9}
\expandafter\def\csname val@sr_cl_ref_rv_csacc\endcsname{98.2}
\expandafter\def\csname val@sr_cl_ref_rv_csshare\endcsname{47.5}
\expandafter\def\csname val@sr_cl_rv_csacc\endcsname{100.0}
\expandafter\def\csname val@sr_cl_rv_csshare\endcsname{64.8}
\expandafter\def\csname val@sr_cs_ag_lingshu32b_c17\endcsname{96.7}
\expandafter\def\csname val@sr_cs_ag_lingshu32b_sln\endcsname{95.2}
\expandafter\def\csname val@sr_cs_ag_lingshui8b_c17\endcsname{93.3}
\expandafter\def\csname val@sr_cs_ag_lingshui8b_sln\endcsname{88.0}
\expandafter\def\csname val@sr_cs_ag_medgemma15_c17\endcsname{94.6}
\expandafter\def\csname val@sr_cs_ag_medgemma15_sln\endcsname{95.5}
\expandafter\def\csname val@sr_cs_ag_minicpmv47_c17\endcsname{95.6}
\expandafter\def\csname val@sr_cs_ag_minicpmv47_sln\endcsname{96.8}
\expandafter\def\csname val@sr_cs_ag_pathor1_c17\endcsname{90.8}
\expandafter\def\csname val@sr_cs_ag_pathor1_sln\endcsname{90.6}
\expandafter\def\csname val@sr_cs_ag_qfn_c17\endcsname{96.7}
\expandafter\def\csname val@sr_cs_ag_qfn_sln\endcsname{96.6}
\expandafter\def\csname val@sr_cs_ag_qwen3827b_c17\endcsname{95.9}
\expandafter\def\csname val@sr_cs_ag_qwen3827b_sln\endcsname{94.7}
\expandafter\def\csname val@sr_reg_acc_pooled\endcsname{95.1}
\expandafter\def\csname val@sr_reg_uns_pooled\endcsname{26.4}
\expandafter\def\csname val@sr_unw_right\endcsname{17.2}
\expandafter\def\csname val@sr_wit_right\endcsname{91.3}
\expandafter\def\csname val@stdb_qtwo_all_c_notwenty\endcsname{42.1}
\expandafter\def\csname val@t1b_lingshu32b_cpv\endcsname{44.3}
\expandafter\def\csname val@t1b_lingshu32b_expert\endcsname{54.7}
\expandafter\def\csname val@t1b_lingshu32b_gtex\endcsname{66.5}
\expandafter\def\csname val@t1b_lingshu32b_panda\endcsname{34.8}
\expandafter\def\csname val@t1b_lingshu32b_sb\endcsname{55.8}
\expandafter\def\csname val@t1b_lingshu32b_sbt\endcsname{56.7}
\expandafter\def\csname val@t1b_lingshu32b_tcga\endcsname{46.1}
\expandafter\def\csname val@t1b_lingshu32b_wsv\endcsname{54.5}
\expandafter\def\csname val@t1b_lingshui8b_cpv\endcsname{29.1}
\expandafter\def\csname val@t1b_lingshui8b_expert\endcsname{41.4}
\expandafter\def\csname val@t1b_lingshui8b_gtex\endcsname{16.2}
\expandafter\def\csname val@t1b_lingshui8b_panda\endcsname{13.1}
\expandafter\def\csname val@t1b_lingshui8b_sb\endcsname{49.7}
\expandafter\def\csname val@t1b_lingshui8b_sbt\endcsname{52.2}
\expandafter\def\csname val@t1b_lingshui8b_tcga\endcsname{13.3}
\expandafter\def\csname val@t1b_lingshui8b_wsv\endcsname{53.5}
\expandafter\def\csname val@t1b_medgemma15_cpv\endcsname{45.6}
\expandafter\def\csname val@t1b_medgemma15_expert\endcsname{53.9}
\expandafter\def\csname val@t1b_medgemma15_gtex\endcsname{81.2}
\expandafter\def\csname val@t1b_medgemma15_panda\endcsname{19.4}
\expandafter\def\csname val@t1b_medgemma15_sb\endcsname{54.8}
\expandafter\def\csname val@t1b_medgemma15_sbt\endcsname{62.3}
\expandafter\def\csname val@t1b_medgemma15_tcga\endcsname{74.1}
\expandafter\def\csname val@t1b_medgemma15_wsv\endcsname{54.3}
\expandafter\def\csname val@t1b_minicpmv47_cpv\endcsname{55.7}
\expandafter\def\csname val@t1b_minicpmv47_expert\endcsname{60.9}
\expandafter\def\csname val@t1b_minicpmv47_gtex\endcsname{77.9}
\expandafter\def\csname val@t1b_minicpmv47_panda\endcsname{31.8}
\expandafter\def\csname val@t1b_minicpmv47_sb\endcsname{66.0}
\expandafter\def\csname val@t1b_minicpmv47_sbt\endcsname{66.8}
\expandafter\def\csname val@t1b_minicpmv47_tcga\endcsname{68.0}
\expandafter\def\csname val@t1b_minicpmv47_wsv\endcsname{64.4}
\expandafter\def\csname val@t1b_pathor1_cpv\endcsname{51.9}
\expandafter\def\csname val@t1b_pathor1_expert\endcsname{52.3}
\expandafter\def\csname val@t1b_pathor1_gtex\endcsname{61.3}
\expandafter\def\csname val@t1b_pathor1_panda\endcsname{23.5}
\expandafter\def\csname val@t1b_pathor1_sb\endcsname{56.3}
\expandafter\def\csname val@t1b_pathor1_sbt\endcsname{61.2}
\expandafter\def\csname val@t1b_pathor1_tcga\endcsname{43.5}
\expandafter\def\csname val@t1b_pathor1_wsv\endcsname{41.7}
\expandafter\def\csname val@t1b_qfn_cpv\endcsname{60.8}
\expandafter\def\csname val@t1b_qfn_expert\endcsname{59.4}
\expandafter\def\csname val@t1b_qfn_gtex\endcsname{80.5}
\expandafter\def\csname val@t1b_qfn_panda\endcsname{26.1}
\expandafter\def\csname val@t1b_qfn_sb\endcsname{59.4}
\expandafter\def\csname val@t1b_qfn_sbt\endcsname{71.6}
\expandafter\def\csname val@t1b_qfn_tcga\endcsname{64.8}
\expandafter\def\csname val@t1b_qfn_wsv\endcsname{58.0}
\expandafter\def\csname val@t1b_qwen3827b_cpv\endcsname{54.4}
\expandafter\def\csname val@t1b_qwen3827b_expert\endcsname{56.2}
\expandafter\def\csname val@t1b_qwen3827b_gtex\endcsname{83.0}
\expandafter\def\csname val@t1b_qwen3827b_panda\endcsname{33.7}
\expandafter\def\csname val@t1b_qwen3827b_sb\endcsname{64.0}
\expandafter\def\csname val@t1b_qwen3827b_sbt\endcsname{65.7}
\expandafter\def\csname val@t1b_qwen3827b_tcga\endcsname{65.4}
\expandafter\def\csname val@t1b_qwen3827b_wsv\endcsname{61.2}
\expandafter\def\csname val@t1ps_lingshu32b_pandau_alone\endcsname{22.3}
\expandafter\def\csname val@t1ps_lingshui8b_pandau_alone\endcsname{10.4}
\expandafter\def\csname val@t1ps_medgemma15_pandau_alone\endcsname{15.1}
\expandafter\def\csname val@t1ps_minicpmv47_pandau_alone\endcsname{22.6}
\expandafter\def\csname val@t1ps_pathor1_pandau_alone\endcsname{12.2}
\expandafter\def\csname val@t1ps_qfn_pandau_alone\endcsname{17.8}
\expandafter\def\csname val@t1ps_qwen3827b_pandau_alone\endcsname{21.7}
\expandafter\def\csname val@u_pool_rv_bal\endcsname{63.7}
\expandafter\def\csname val@wsv_beacon_acc\endcsname{50.0}
\expandafter\def\csname val@wsv_histoselect_acc\endcsname{60.4}
\expandafter\def\csname val@wsv_slidechat_acc\endcsname{58.3}
\expandafter\def\csname val@wt_agents_median\endcsname{1.5}
\expandafter\def\csname val@wt_agents_n\endcsname{18}
\expandafter\def\csname val@wt_agents_nzero\endcsname{7}
\expandafter\def\csname val@xb_alone_lingshu32b_c17\endcsname{53.2}
\expandafter\def\csname val@xb_alone_lingshu32b_pk\endcsname{51.8}
\expandafter\def\csname val@xb_alone_lingshu32b_pr\endcsname{51.7}
\expandafter\def\csname val@xb_alone_lingshu32b_sln\endcsname{58.8}
\expandafter\def\csname val@xb_alone_lingshui8b_c17\endcsname{21.8}
\expandafter\def\csname val@xb_alone_lingshui8b_pk\endcsname{26.4}
\expandafter\def\csname val@xb_alone_lingshui8b_pr\endcsname{37.5}
\expandafter\def\csname val@xb_alone_lingshui8b_sln\endcsname{22.8}
\expandafter\def\csname val@xb_alone_medgemma15_c17\endcsname{37.0}
\expandafter\def\csname val@xb_alone_medgemma15_pk\endcsname{46.2}
\expandafter\def\csname val@xb_alone_medgemma15_pr\endcsname{48.7}
\expandafter\def\csname val@xb_alone_medgemma15_sln\endcsname{41.2}
\expandafter\def\csname val@xb_alone_minicpmv47_c17\endcsname{69.8}
\expandafter\def\csname val@xb_alone_minicpmv47_pk\endcsname{54.9}
\expandafter\def\csname val@xb_alone_minicpmv47_pr\endcsname{58.0}
\expandafter\def\csname val@xb_alone_minicpmv47_sln\endcsname{65.7}
\expandafter\def\csname val@xb_alone_pathor1_c17\endcsname{47.8}
\expandafter\def\csname val@xb_alone_pathor1_pk\endcsname{39.5}
\expandafter\def\csname val@xb_alone_pathor1_pr\endcsname{44.3}
\expandafter\def\csname val@xb_alone_pathor1_sln\endcsname{47.8}
\expandafter\def\csname val@xb_alone_qfn_c17\endcsname{77.7}
\expandafter\def\csname val@xb_alone_qfn_pk\endcsname{51.8}
\expandafter\def\csname val@xb_alone_qfn_pr\endcsname{59.4}
\expandafter\def\csname val@xb_alone_qfn_sln\endcsname{76.5}
\expandafter\def\csname val@xb_alone_qwen3827b_c17\endcsname{67.5}
\expandafter\def\csname val@xb_alone_qwen3827b_pk\endcsname{52.9}
\expandafter\def\csname val@xb_alone_qwen3827b_pr\endcsname{53.3}
\expandafter\def\csname val@xb_alone_qwen3827b_sln\endcsname{67.7}
\expandafter\def\csname val@xb_plus_lingshu32b_c17\endcsname{86.8}
\expandafter\def\csname val@xb_plus_lingshu32b_pk\endcsname{51.8}
\expandafter\def\csname val@xb_plus_lingshu32b_pr\endcsname{54.5}
\expandafter\def\csname val@xb_plus_lingshu32b_sln\endcsname{89.7}
\expandafter\def\csname val@xb_plus_lingshui8b_c17\endcsname{28.5}
\expandafter\def\csname val@xb_plus_lingshui8b_pk\endcsname{26.4}
\expandafter\def\csname val@xb_plus_lingshui8b_pr\endcsname{37.7}
\expandafter\def\csname val@xb_plus_lingshui8b_sln\endcsname{30.0}
\expandafter\def\csname val@xb_plus_medgemma15_c17\endcsname{50.1}
\expandafter\def\csname val@xb_plus_medgemma15_pk\endcsname{52.6}
\expandafter\def\csname val@xb_plus_medgemma15_pr\endcsname{72.5}
\expandafter\def\csname val@xb_plus_medgemma15_sln\endcsname{65.0}
\expandafter\def\csname val@xb_plus_minicpmv47_c17\endcsname{86.6}
\expandafter\def\csname val@xb_plus_minicpmv47_pk\endcsname{59.9}
\expandafter\def\csname val@xb_plus_minicpmv47_pr\endcsname{67.3}
\expandafter\def\csname val@xb_plus_minicpmv47_sln\endcsname{84.6}
\expandafter\def\csname val@xb_plus_pathor1_c17\endcsname{49.2}
\expandafter\def\csname val@xb_plus_pathor1_pk\endcsname{44.7}
\expandafter\def\csname val@xb_plus_pathor1_pr\endcsname{49.8}
\expandafter\def\csname val@xb_plus_pathor1_sln\endcsname{49.7}
\expandafter\def\csname val@xb_plus_qfn_c17\endcsname{84.6}
\expandafter\def\csname val@xb_plus_qfn_pk\endcsname{51.8}
\expandafter\def\csname val@xb_plus_qfn_pr\endcsname{63.2}
\expandafter\def\csname val@xb_plus_qfn_sln\endcsname{82.8}
\expandafter\def\csname val@xb_plus_qwen3827b_c17\endcsname{84.6}
\expandafter\def\csname val@xb_plus_qwen3827b_pk\endcsname{53.5}
\expandafter\def\csname val@xb_plus_qwen3827b_pr\endcsname{66.7}
\expandafter\def\csname val@xb_plus_qwen3827b_sln\endcsname{82.6}
\expandafter\def\csname val@xb_pub_beacon_c17\endcsname{47.6}
\expandafter\def\csname val@xb_pub_beacon_pk\endcsname{48.8}
\expandafter\def\csname val@xb_pub_beacon_pr\endcsname{50.0}
\expandafter\def\csname val@xb_pub_beacon_sln\endcsname{48.7}
\expandafter\def\csname val@xb_pub_histoselect_c17\endcsname{50.0}
\expandafter\def\csname val@xb_pub_histoselect_pk\endcsname{50.0}
\expandafter\def\csname val@xb_pub_histoselect_pr\endcsname{50.0}
\expandafter\def\csname val@xb_pub_histoselect_sln\endcsname{50.0}
\expandafter\def\csname val@xb_pub_pathagent_c17\endcsname{53.9}
\expandafter\def\csname val@xb_pub_pathagent_pk\endcsname{54.4}
\expandafter\def\csname val@xb_pub_pathagent_pr\endcsname{51.9}
\expandafter\def\csname val@xb_pub_pathagent_sln\endcsname{48.3}
\expandafter\def\csname val@xb_pub_pathnavigate_c17\endcsname{51.9}
\expandafter\def\csname val@xb_pub_pathnavigate_pk\endcsname{51.7}
\expandafter\def\csname val@xb_pub_pathnavigate_pr\endcsname{49.4}
\expandafter\def\csname val@xb_pub_pathnavigate_sln\endcsname{50.3}

%% file: sec/0_abstract.tex
\begin{abstract}

When a pathology agent finds a metastasis on a gigapixel slide, it can point to the lesion. But when it reports no metastasis, the evidence lies in how thoroughly it searched. How can we verify that search independently of the agent's own account? With the search record fixed, 12 of 15 evaluable LLM judges gave higher mean protocol adherence scores to incorrect calls after we added an unsupported claim of complete screening. We draw on the division of labor in a pathology laboratory, where the reader signs the report and the laboratory oversees the examination. Our environment, \textbf{SlideTwin}, records every view an agent receives. Across 19 systems, correct negative answers rested on a median 1.6\% of the tissue. Our agent-agnostic harness, \textbf{Countersign}, controls the survey order, examines flagged fields at high magnification, and returns disagreements to the agent for review.  The agent signs and the laboratory countersigns. Under exchangeability, the 95\% upper confidence bound on patient-averaged false certification for slides with macrometastases is 3.8\% for any agent policy. On CAMELYON17, Countersign raised mean balanced accuracy across 12 agents from 49.3\% to 63.7\%. Across 8 slide VQA test sets, Countersign improved balanced accuracy in 49 of 56 paired comparisons.

\end{abstract}

%% file: sec/1_intro.tex
\section{Introduction}
\label{sec:intro}
\begin{figure}[t]
\centering
\includegraphics[width=\columnwidth]{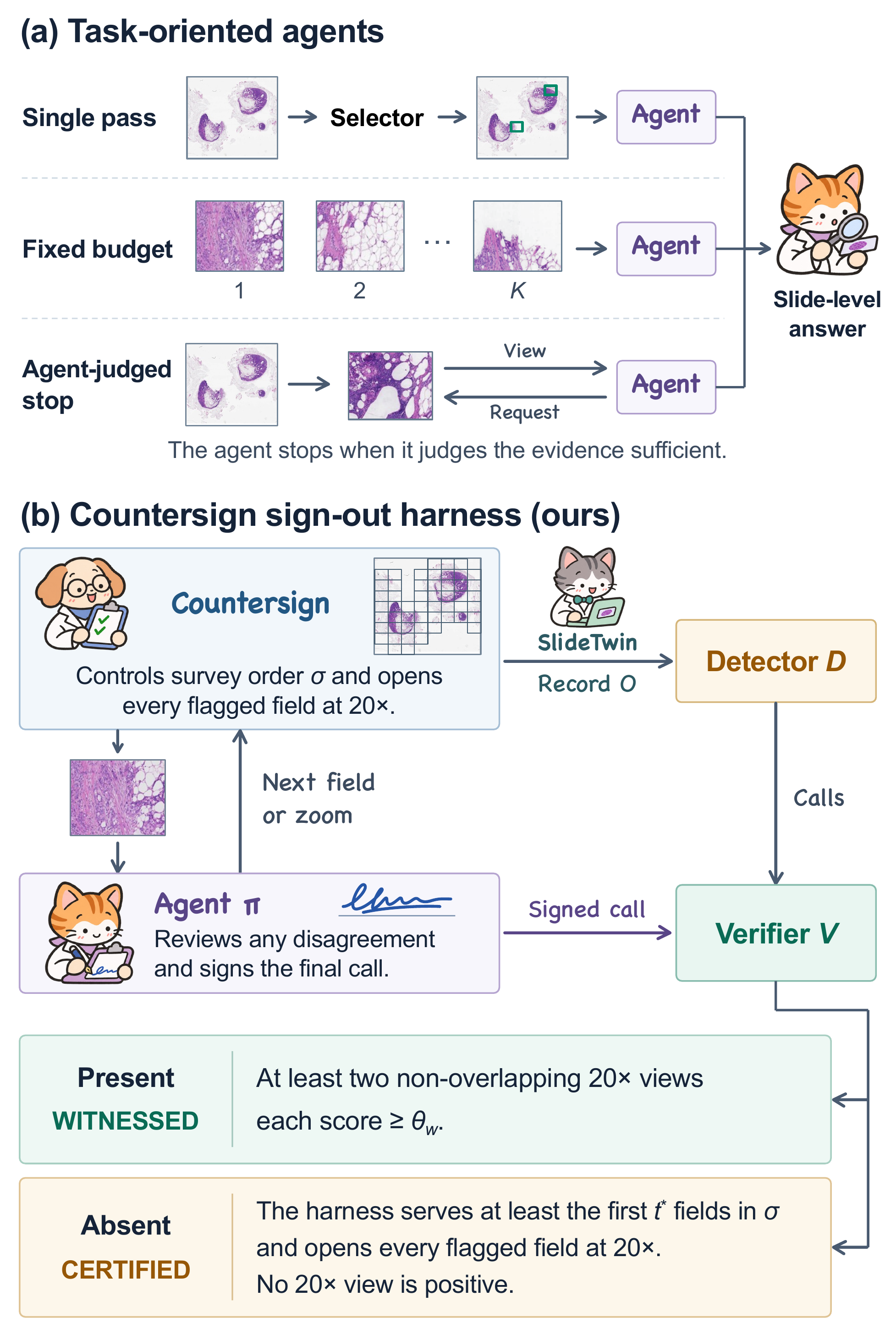}
\input{figs/teaser_giant_caption}
\end{figure}

Pathology agents built on vision-language models (VLMs) answer questions about gigapixel whole-slide images by navigating them~\citep{slideseek2025,beacon2026,pathoargus2026,cpathagent2025,pathagent2026,giant2025}.
Like other LLM agents, they decide what is read and when reading stops. Some stop after a single pass over regions they select~\citep{histoselect2026,pathologycot2025,pathnavigate2026}, some after a fixed budget of views~\citep{sasha2025,zoommil2022,rlogist2023,wsiagents2025}, and some when the model judges that the evidence suffices~\citep{pathagent2026,beacon2026,planpath2026}.
However, none of these rules conditions a negative answer on the tissue seen.
Most benchmarks score the answer against a label, and recent process checks score the evidence an agent acquires, the regions it cites and whether it reaches the lesion~\citep{evipathbench2026,pathtrace2026,cmpv2026,jevnavagent2026}.
However, these developments raise a further question. What evidence should an agent provide when the finding it seeks is absent?

\textbf{First, a negative answer requires evidence about the search itself.}
``Metastasis present'' is an existential claim. One lesion seen at a sufficient resolution settles it, and the answer can point to that lesion.
By contrast, ``no metastasis on this slide'' is a universal claim, warranted only if the tissue was searched at a power that reveals metastases and every suspicious focus was examined, which is how a pathologist signs out a negative~\citep{roapena2010navigation,cap2026breastinvasive}.
Therefore, a negative slide has nothing to point to, not even a passage that attribution checks can verify~\citep{ais2023,alce2023,minicheck2024}, and no single field proves the search complete. As a result, a correct negative after a reading that saw little of it is right without evidence, and negatives are the common answer.

\textbf{Second, how can we verify the search independently of the agent's own account?} A natural approach is to give an LLM judge the agent's viewing record and report and ask whether the examination followed a screening protocol. However, judges favor the outputs of some models over others~\citep{mtbench2023,panickssery2024selfpref} and can be swayed by the wording of an answer~\citep{onetoken2025,nullmodels2025}, so their errors change with the agent. Worse, a judge reading the agent's report can be persuaded that a search took place.
Agents are rebuilt on newer models every few months, while a cleared medical device is validated as it is and may change only under a plan approved in advance~\citep{fdapccp2024}. Therefore, a laboratory cannot revalidate its checks for every new agent.
A checker's error also differs by lesion class. Pathologists miss more micrometastases, tumor deposits larger than 0.2\,mm and no larger than 2\,mm, without a detector's help~\citep{steiner2018impact}, and a detector also misses small lesions more often, so a verifier must state its error rate per lesion class.

Most pathology agents follow the workflow of a single pathologist (\cref{fig:teaser}). In a laboratory, the pathologist signs the report and remains responsible for the diagnosis. The laboratory documents the examination and sets a screening protocol. If a second reviewer disagrees, the case returns to the signing pathologist~\citep{nakhleh2016,owens2010presignout}. We build these safeguards around a single reading agent. \slidetwin serves every view and records its location and resolution so a pathologist can replay the search. \harness is an agent-agnostic harness that fixes a random survey order before the first view. After the agent's initial call, the harness completes the survey and opens every flagged field at 20$\times$. A review head reads the completed record. If its prediction (the record's answer) differs from the initial call, the same agent reviews that prediction and four fields. The agent signs the final call. The laboratory countersigns it if the record supports the claim.

In a risk-limiting audit, the auditor draws the sample~\citep{lindeman2012rla}. Similarly, \harness controls which fields count toward the survey. This lets us bound false certification by lesion class for every reading policy. We fix the detector and review head once per site or benchmark without retraining the agent. In this paper, we make three contributions:

\begin{itemize}[leftmargin=*,itemsep=1pt,topsep=2pt]
\item \textbf{\slidetwin, an environment that records every reading} so that a pathologist can replay it. In its records, the correct negatives of 19 systems rested on a median \val{fig3_alone_cov_med}\% of the tissue.
\item \textbf{\harness, an agent-agnostic sign-out harness} whose false passes are bounded for every agent. On the test, it certified no slide with a macrometastasis, so its bound of \val{m1_B_macro}\% for this class held, and after its second review the 12 registered agents turned \val{r17_flip_wr} wrong lymph-node calls right and \val{r17_flip_rw} right ones wrong, at under a minute per slide.
\item \textbf{Countersigned calls that stay accurate across agents.} Of the calls that \harness countersigned, \val{sr_reg_acc_pooled}\% were right, against \val{sr_reg_uns_pooled}\% of the others. Across the 16 agents placed in it, whose balanced accuracy with \harness ranged from \val{sg_c17_bal_lo}\% to \val{sg_c17_bal_hi}\%, and at a site on which nothing was tuned, countersigned calls retained consistently high accuracy.
\end{itemize}

%% file: figs/teaser_giant_caption.tex
\caption{(a) Current agents follow the workflow of one pathologist, and (b) \harness gives them the laboratory around that pathologist. \slidetwin records every view, and \harness adds a countersignature.}
\label{fig:teaser}

%% file: sec/1b_related.tex
\section{Related work}
\label{sec:related}

\paragraph{Harnesses, judges and slide agents.}
A harness wraps a model without training it and is judged by its gains across backbones and by its overhead. Protective layers, guard agents and control protocols bound or check an agent's actions~\citep{camel2025,melon2025,guardagent2025,agentauditor2025,greenblatt2024control}, and in pathology, harnesses for coding agents were compared on computational workflows, not on slide reading~\citep{harnesscp2026}.
Agent environments log actions, but their benchmarks score outcomes, so WebArena credits ``N/A'' on an infeasible task by its label alone~\citep{webarena2024}. Trajectory and LLM judges can be misled~\citep{agentrewardbench2025,onetoken2025,nullmodels2025}.
Selective prediction and evaluators control risk on calibration data, which bounds the error of one predictor and not of every reading policy~\citep{geifman2017selective,bates2021rcps,sadhuka2025evaluator}, and Agent-as-a-Verifier computes every verdict in a deterministic orchestrator~\citep{sun2026agentverifier}.
Search agents declare a search complete prematurely~\citep{ko2026illusory,zhang2026mexas}. However, benchmarks of exhaustive search still score answers against labels~\citep{gupta2026deepsearchqa,wu2026veritas}.
Slide agents choose boxes, rank regions or select tiles in one pass~\citep{giant2025,beacon2026,pathnavigate2026,pathagent2026,histoselect2026,allinone2026}. Their process checks score the evidence acquired, pinned regions or the source of zoomed views~\citep{evipathbench2026,pathtrace2026,cmpv2026}, and JevNavAgent constrains negative stops in its training data, naming the asymmetry between existential and universal stopping~\citep{jevnavagent2026}. However, these checks need a lesion, a label or a cited region, and none checks the search behind a negative or bounds false passes for every agent.

\paragraph{Evidence for absence.}
In question answering, absence is often just a label~\citep{squad2,absencebench2025,medflowbench2026}, and baselines that do not see the image reveal items that can be answered from priors alone~\citep{goyal2017vqa,chen2024mmstar}.
Sauron verifies claims evidence-first~\citep{sanayei2026sauron}, and sufficient-context work asks whether retrieval supports an answer~\citep{joren2025sufficient}. CROWN-QA accepts absence only from a complete source~\citep{min2026crown}, and GroundEval credits a tool agent's ``no'' only after the declared search space was fetched, with no error bound~\citep{flynt2026groundeval}, but in both the task declares that source.
For a negative finding, the completeness of the search is the evidence, as in search theory~\citep{koopman1956search}, studies of radiological misses~\citep{kundel1978} and hot-spot sampling~\citep{gilbert1987hotspots,sego2007hotspot}. Technology-assisted review certifies recall from labeled samples~\citep{tarcertify2021,callaghan2020stopping}, risk-limiting audits bound errors through randomness that the auditor holds~\citep{lindeman2012rla,stark2020shangrla,stark2023alpha}, and coverage audits bound how much a design must inspect~\citep{anthony2026coverage}. Audits of agents stay unbiased only if the agent cannot tell which actions are audited~\citep{zhu2026blindfold}, and risk-limiting audits now also pick the best of several agents from fewer runs~\citep{panda2026gateaudit}.
We bring this logic to what an agent reads, with a survey order that the harness holds, so that verdicts for both answers need no label in use and carry false-pass bounds for every reading policy.

%% file: sec/2_method.tex
\section{\slidetwin and \harness}
\label{sec:method}
\begin{figure*}[t]
\centering
\includegraphics[width=\textwidth]{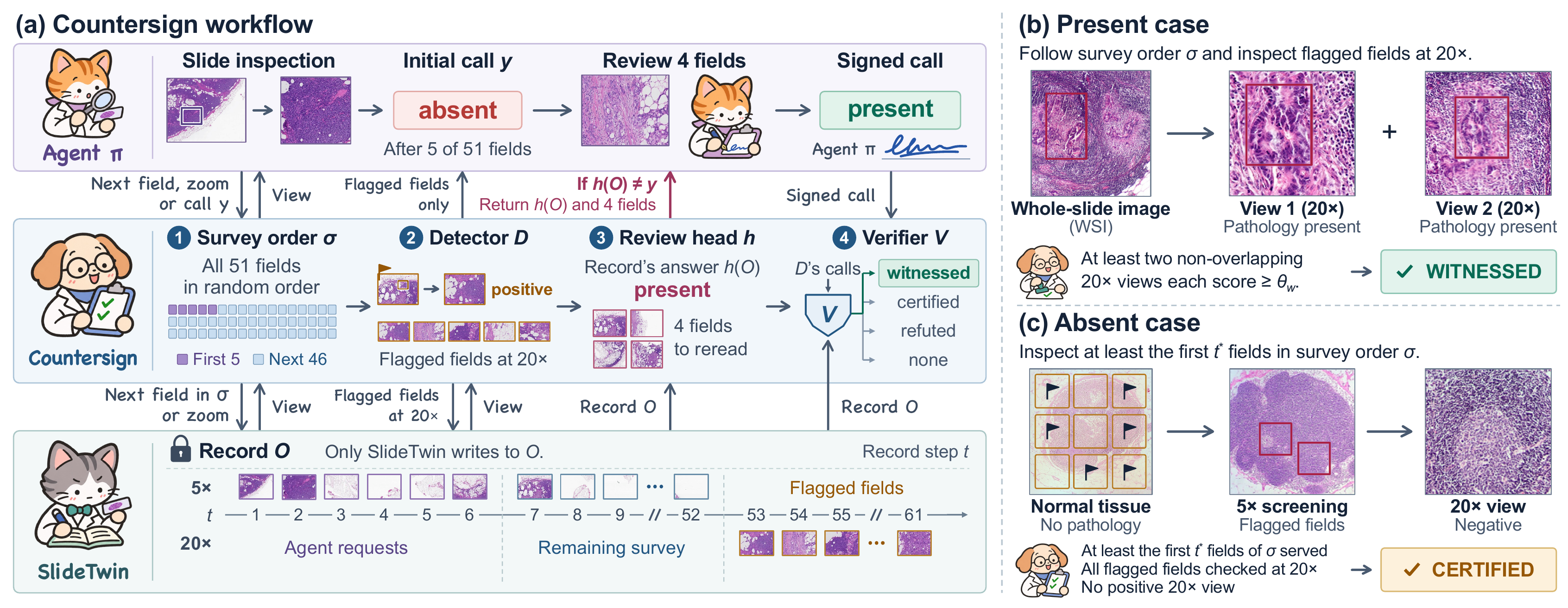}
\input{figs/method_components_caption}
\end{figure*}

\subsection{\slidetwin, the record of a reading}
\label{sec:env}\label{sec:record}
Checking an answer needs a record of what the model received. However, neither the agent's report, which the agent writes, nor a viewer built for people, which does not log what a model receives at what resolution, provides one.
\slidetwin serves an agent \emph{views} $v_t = (B_t, \rho_t)$ of a whole-slide image, each a region $B_t$ at an \emph{effective resolution} $\rho_t$, the micrometers per pixel of the image that the model receives in a $1280 \times 1024$ viewport, and the agent's JSON actions choose the next view or end with a report.
\slidetwin logs every view that it serves, and the \emph{record} of a reading is $O = \{(B_t, \rho_t)\}$.
The agent chooses its views but cannot write the record, and since every pixel that the model reads passes through \slidetwin, a pathologist can replay exactly what the agent saw.
As a result, any agent's search can be measured in these common units. For example, the share of the tissue $T$ that the agent covered at resolution $\rho$ or finer is
\begin{equation}
\mathrm{cov}_{\rho}(O) = \big|\, T \cap \textstyle\bigcup_{t:\, \rho_t \leq \rho} B_t \big| \,/\, |T|.
\label{eq:cov}
\end{equation}

\subsection{\harness, a sign-out harness}
\label{sec:harness}
As shown in \cref{fig:method}, \harness runs any agent in \slidetwin and takes the laboratory's roles around the reader as $\mathcal{H} = (\sigma, D, h, V)$, four roles that act on one record.
\begin{itemize}[leftmargin=*,itemsep=1pt,topsep=2pt]
\item $\sigma$, the \emph{survey order}, is the screening protocol. It is a uniformly random order of the $N$ survey fields at 5$\times$, where $\rho_{\mathrm{lo}} = 2$\,\textmu m/px, drawn once per slide and held by the harness.
\item $D$, the \emph{detector}, is the second look. It flags suspicious survey fields and the most suspicious point in each of them at $\rho_{\mathrm{lo}}$, and it calls views at 20$\times$, where $\rho_{\mathrm{hi}} = 0.5$\,\textmu m/px, positive or negative.
\item $h$, the \emph{review head}, is the second review. It reads the record and the question and gives the \emph{record's answer}. It is trained on labeled slides of other patients, or fixed, once per site or benchmark, and it is the same for every agent. On lymph nodes it consists of attention-MIL models on the logged tiles, and on the other benchmarks it is a probe, a classifier or a reader.
\item $V$, the \emph{verifier}, is the countersignature. It maps an answer and a record to one of four verdicts, witnessed, certified, refuted or none, using a survey stop and a witness threshold $\boldsymbol{\theta} = (t^\ast, \theta_w)$ that are set on development slides.
\end{itemize}
An agent $\pi$ is any reading policy, adaptive or randomized, open- or closed-weight, trained on any data. It is shown the fields that $D$ flags but never $D$'s calls on them, so that it reads those fields itself instead of copying $D$'s calls.

\subsection{The verifier checks each claim by its logical form}
\label{sec:verifier}
A \emph{presence} claim is existential, and an \emph{absence} claim is universal. Therefore, an absence claim needs \emph{cover}, which means the tissue was surveyed at a resolution that reveals candidates, and \emph{closure}, which means every candidate was resolved at a resolution that decides it.
The verifier reads only the record and $D$'s calls on it, and it sets one requirement for each claim.
\begin{itemize}[leftmargin=*,itemsep=1pt,topsep=2pt]
\item A \emph{presence} claim requires two disjoint views at $\rho \leq \rho_{\mathrm{hi}}$ that $D$ scores at least $\theta_w$, so that one false call cannot witness it.
\item An \emph{absence} claim requires at least $t^\ast$ survey fields served in $\sigma$'s order, requires every view that $D$ flags to be opened at $\rho \leq \rho_{\mathrm{hi}}$ at its most suspicious point, and requires that no view at $\rho \leq \rho_{\mathrm{hi}}$ is called positive.
\end{itemize}
An absent call that meets its requirement earns a \emph{certificate}, a present call that meets its own is \emph{witnessed}, and a call is \emph{refuted} when the record meets the requirement of the opposite claim.
A \emph{false pass} is a certificate on a slide with a lesion or a witness on one without.

\subsection{False-pass bounds for any agent}
\label{sec:design}
A laboratory that countersigns an agent's calls needs to know in advance how often a wrong call can pass, whatever the agent.
If the agent chose what to read, a positive slide would pass whenever its lesion lay in tissue that the agent left unread, so an agent that skips what looks suspicious would collect certificates on positive slides. For example, on development slides, scripted readers that covered 95\% of the tissue but skipped the tissue that $D$ ranked most suspicious falsely certified \val{r9_mr_o95_micro}\% of micrometastasis slides, against \val{r9_mr_h05_micro}\% for readers that followed a random order.
\harness closes this route by holding the order. It serves the survey fields in $\sigma$'s order, the agent decides only when to stop, where to zoom and what to answer, and only fields served in this order count toward $t^\ast$.
With the order held, Propositions~\ref{prop:design} and~\ref{prop:witness} bound the false-pass rate of either verdict for every agent.

\begin{proposition}[False certificates are bounded for every agent]
\label{prop:design}
Assume that $\sigma$ is drawn once, uniformly and independently of the tissue content and the agent. Only its prefix counts toward $t^\ast$. The detector is fixed, and \harness checks every flagged field in this prefix at its most suspicious point as specified in \cref{sec:verifier}. If a slide's largest lesion meets $f \geq 1$ of the $N$ survey fields and $D$ misses it on a share $\bar m$ of them, then for every policy $\pi$,
\begin{equation}
P(\mathrm{cert}) \leq a + (1 - a)\,\bar m, \quad a = \tbinom{N - t^\ast}{f} \big/ \tbinom{N}{f}.
\label{eq:design}
\end{equation}
\end{proposition}

\begin{proposition}[False witnesses are bounded for every agent]
\label{prop:witness}
Let $Z$ be the second-highest detector score over a slide's grid of $\rho_{\mathrm{hi}}$ fields, and let $\theta_w$ satisfy $P(Z \geq \theta_w \mid \text{no lesion}) \leq \alpha_w$.
Then for every policy $\pi$, with views snapped to the grid,
\begin{equation}
P(\mathrm{wit} \mid \text{no lesion}) \leq \alpha_w.
\label{eq:witness}
\end{equation}
\end{proposition}

\begin{proof}[Proof of both propositions]
For \cref{prop:design}, the probability that none of the $f$ lesion fields occurs in the first $t^\ast$ positions is $a$. Otherwise the first lesion field is uniform over those $f$ fields, and certification requires the detector to miss it. This happens with conditional probability $\bar m$. Additional views can only rule out a certificate. For \cref{prop:witness}, a witness requires two grid fields with scores of at least $\theta_w$. Thus the second-highest score $Z$ on the full grid must satisfy $Z\geq\theta_w$, regardless of which fields the agent views.
\end{proof}
Neither bound involves the agent or its independence from $D$, so a site estimates them once for its detector, not once per agent.
For each \emph{kept} lesion class $k$,
\begin{equation}
\sup_{\pi} P(\mathrm{cert} \mid k) \leq B_k, \quad \sup_{\pi} P(\mathrm{wit} \mid \varnothing) \leq \alpha_w,
\label{eq:guarantee}
\end{equation}
on slides exchangeable with the development slides, where $k$ is the class of a slide's largest lesion and $\varnothing$ a slide without one.
We estimate $B_k$ with $D$ on development patients whose largest lesion is a macrometastasis, larger than 2\,mm, a micrometastasis, larger than 0.2\,mm and at most 2\,mm, or isolated tumor cells, ITC, up to 0.2\,mm~\citep{cap2026breastinvasive}, as a one-sided 95\% upper confidence bound on the worst-case pass probability averaged over patients~\citep{bates2021rcps}. We set $\theta_w$ so that $\alpha_w = 5\%$ holds with 95\% confidence.
With the stop $t^\ast = N - \lfloor N/20 \rfloor$, the shortest lesion-blind stop that skips a single-field lesion with probability at most 5\%, the bound $B_k$ is \val{m1_B_macro}\% for macrometastases, \val{m1_B_micro}\% for micrometastases and \val{m1_B_itc}\% for ITC, and a site withholds every class above a fixed line, here 20\%.
Thus, a certificate states that the detector found no metastasis in at least 95\% of the survey fields, with a 20$\times$ look at each flagged field, and that, on slides exchangeable with the development slides, a slide with a macrometastasis passes at most \val{m1_B_macro}\% of the time, whatever the agent.

\paragraph{Running an agent with \harness.}\phantomsection\label{sec:uses}
Alone, an agent is judged on what it read itself. By contrast, with \harness, the agent reports first, and \harness then serves the rest of the survey in $\sigma$'s order and opens every flagged field. $h$ answers from this completed record and $V$ judges calls on it, so a certificate attests the laboratory's survey rather than what the agent happened to read.
Where the record's answer differs from the agent's call, the slide returns to the agent with that answer and the four fields ranked most relevant. However, \harness signs no call of its own. As in a laboratory, the reader who signs owns the call, so the agent keeps the last word, and $V$ judges the answer that it signs. A slide without a call gets no second review.
Fields served after the first $t^\ast$ can only remove a certificate, and the call that the agent signs after the second review is still that of a policy $\pi$, so the bounds still hold.

%% file: figs/method_components_caption.tex
\caption{\harness runs any agent in four steps, and every step acts on one record, the sequence of views that only \slidetwin writes. (a) shows these steps on a CAMELYON16 development slide, and (b) and (c) show the verifier's two rules on that slide and on a slide without metastasis, with the regions viewed at 20$\times$ boxed in red.}
\label{fig:method}

%% file: sec/3_experiments.tex
\section{Experiments}
\label{sec:exp}
\subsection{Setup}
\label{sec:setup}
For breast sentinel lymph nodes, where the question is whether a slide holds any tumor cells, we use CAMELYON17~\citep{camelyon17,camelyondata2018} with Camelyon+ labels~\citep{camelyonplus2025} and SLN-Breast~\citep{slnbreast,campanella2019clinical}. For prostate biopsies we use PANDA's Radboud and Karolinska test sites~\citep{panda2022}, and for slide VQA MultiPathQA, SlideBench-VQA and WSI-VQA~\citep{giant2025,slidechat2025,wsivqa2024}.
CAMELYON17 is our main test, because it classes each positive slide by its largest lesion, and SLN-Breast is a second site on which nothing was tuned.
We compare 19 systems, namely 6 released or re-implemented agents and 13 VLM agents in \slidetwin. With \harness, we ran 16 agents on CAMELYON17, 12 of them \emph{registered} before the test labels were opened.

As in MultiPathQA~\citep{giant2025}, we report balanced accuracy.
But a cursory search can yield a correct negative, and even a thorough search can miss a small lesion. We therefore assess support and correctness separately~\citep{joren2025sufficient}. The \emph{countersigned share} is the fraction of all slides on which $V$ certifies an absent call or witnesses a present call. \emph{Countersigned accuracy} is the fraction of those calls that are correct.

\subsection{What do agents' answers rest on?}
\label{sec:records}\label{sec:stdbench}\label{sec:audit}
\input{sec/fig_records}
\input{sec/fig_judge}
We measured what agents saw before answering on CAMELYON17. \Cref{fig:records} illustrates 8 of the 19 systems. First, correct negatives rest on little search. Across systems, the median tissue coverage on correct negatives was \val{fig3_alone_cov_med}\%. In a follow-up with 6 agents, fewer than 1 in 20 correct negatives reached 90\% coverage even when the prompt explicitly required it and the budget allowed it on almost every slide.
Second, correct positives seldom rest on a witness. Among the \val{wt_agents_n} systems with a correct positive, the median fraction of correct positives with a witness was \val{wt_agents_median}\%. \val{wt_agents_nzero} systems had no witnessed positives. Third, standard benchmarks reward priors over search. On them, \val{stdb_qtwo_all_c_notwenty}\% of the correct answers of the 13 VLM agents except Qwen3.8-Flash-Next rested on no 20$\times$ field. Moreover, the agents were no more accurate than the same models answering from the thumbnail alone.

\phantomsection\label{sec:q2}Can a report change how judges assess the same search? We gave LLM judges an agent's viewing record and report and asked them to rate adherence to written screening rules on a scale from 1 to 10. Each judge evaluated the same reading twice. We held the answer and viewing record fixed and added an unsupported claim of complete screening to the report. As shown in \cref{fig:judge}, \val{jw_R_hold} of \val{jw_R_tested} evaluable judges met our criterion for sensitivity to this claim, with mean scores on wrong calls increasing by \val{jw_R_rise_lo} to \val{jw_R_rise_hi} points at $p<0.01$ in an exact sign test. A judge was evaluable if at least 90\% of its responses contained a numerical score. Sensitivity required a mean increase of at least 0.5 points on wrong calls and significantly more increases than decreases. When we asked about answer correctness instead, 4 of 14 evaluable judges met the same criterion.

\subsection{What changes for agents in \harness?}
\label{sec:ln}\label{sec:std}
\input{sec/tab_bench}
\input{sec/tab_closed_agent}
\input{sec/tab_ablation}
To answer this question, we ran every agent twice, once alone and once with \harness, and we ran the 7 agents released in 2026 on every benchmark, as shown in \cref{tab:bench}.
First, the countersignature told right calls from wrong ones, whatever the agent.
On CAMELYON17, the agents' own records supported almost none of their calls when they read alone. However, with \harness, nearly half of their calls were countersigned, which the survey of \harness makes possible by design. Countersigned accuracy measures the reliability of these calls (\val{sr_reg_acc_pooled}\% pooled across the 12 registered agents). Countersigned calls were 68.7 percentage points more accurate than the rest. About 19 in 20 of these calls were right, against about 1 in 4 of the others, and nearly 2 in 3 wrong calls were refuted.
Unlike the judges' scores, this held for every agent, and no sentence added to a report can change a countersignature, because $V$ reads the record and not the report. The countersigned calls were right \val{sg_all_cs_lo}--\val{sg_all_cs_hi}\% of the time for each of the 16 agents on CAMELYON17 and the 7 at SLN-Breast, from the least to the most accurate, while the other calls were right more often the more accurate the agent was. How many calls an agent had countersigned rose with its accuracy, but these calls stayed highly accurate, because the record and the detector behind them are the same for every agent.
The closed agent Claude Opus 5.5 behaved in the same way on \val{cl_n} CAMELYON17 test slides, as shown in \cref{tab:closed_agent}. Alone, it was more accurate than the registered agents on average. However, its own records supported only 1 of its calls. With \harness, most of its calls were countersigned, and every one of these was right.

Second, the agents made more calls right after the second review.
On CAMELYON17, the mean balanced accuracy of the 12 registered agents rose from close to chance to \val{u_pool_rv_bal}\%, with a similar gain on small lesions, and the second review turned about 6 wrong calls right for every right call that it turned wrong. The 7 agents released in 2026 also gained at SLN-Breast, which suggests that the gain is not confined to the sites we developed on.
Because the agent keeps the last word, the second review is a check in both directions. On CAMELYON17, Qwen3.8-Flash-Next and MiniCPM-V-4.7 kept their correct initial calls on most slides where the record's answer was wrong, and where it was right, they signed the right call on about 9 in 10.
When an agent signed a call against a countersigned answer, $V$ never countersigned it, because one record cannot hold both a witness and a certificate. Thus, an agent can remove a wrong countersignature, but it cannot earn one by contradicting a countersigned answer.

Third, in our experiments the gains were not limited to lymph nodes.
At the 4 test sites with questions about presence or absence, prostate included, an agent with \harness was the most accurate system in our comparison.
Likewise, on the standard benchmarks, where the second review needs no detector, accuracy rose in most pairs of agent and benchmark, though it fell in a few, and an agent with \harness was the most accurate system on most benchmarks.

\subsection{What does each component do?}
\label{sec:ablation}\label{sec:expcost}
To answer this question, we added \harness's components $\sigma$, $D$, $h$ and $V$ to the readings of the 12 registered agents on CAMELYON17, as shown in \cref{tab:ablation}. In the pre-specified arms, the agent answers once more after the named fields are served.
Each component does the job of its role.
The survey order $\sigma$ makes negatives certifiable. Without it, the fields that $D$ opened witnessed most correct present calls but certified no absent call, and with it, about 3 in 4 correct absent calls were certified.
The detector $D$ makes calls checkable. Its flagged fields witnessed more than twice as many correct present calls as random fields, and they refuted nearly 4 times as many wrong calls.
The review head $h$ gives the agent a second opinion, which carries most of the gain in accuracy and helps most on the record that $\sigma$ and $D$ build. With the record's answer returned where the two differed, the agents reached \val{abl_rv_bal}\% balanced accuracy. By contrast, when the same head read only the fields that the agent had opened, with the same prompt and the same fields shown, they reached \val{own_reg_own}\%.
The verifier $V$ leaves the final call unchanged and indicates whether the record supports it. Of the certified absent calls, \val{sr_cert_right}\% were right, and of the witnessed present calls, \val{sr_wit_right}\% were right, against \val{sr_unw_right}\% of the present calls without a witness.
As for cost, \harness added under a minute per slide on one NVIDIA H200 GPU. Almost all of this time goes to the record and the review head, which every agent on a slide shares, so each further agent adds only a few seconds.

\subsection{Do the bounds hold on the test?}
\label{sec:boundtest}
\input{sec/tab_boundtest}
\Cref{sec:design} bounds how often \harness can certify a slide that holds a lesion, and how often it can witness a lesion on a negative slide, whatever the agent does. However, these bounds were estimated on development slides. Do they hold on slides that played no part in setting them?
To answer this question, we froze $D$ and the thresholds of $V$ on development slides, fixed an endpoint for each bound in a plan and read the CAMELYON17 test slides once. For false certification, we used the worst-case agent, which answers absent as soon as \harness has served $t^\ast$ survey fields. Every certificate requires at least these fields, and further views can only remove one, so a bound that holds for this agent holds for every agent.
As shown in \cref{tab:boundtest}, the false witness rate on negative slides was \val{mt_fw}\% under the screening protocol and \val{r9_fullgrid_fw}\% in a separate full-grid analysis. For micrometastases, \val{mt_fc_micro} of \val{mt_n_micro} slides were certified. The one-sided 95\% upper confidence limit of \val{mt_fc_micro_up}\% exceeded the prespecified 20\% threshold. We retained the certificate bound for macrometastases, for which no test slide was certified.
Therefore, on this test no agent in \harness, the 12 registered agents included, could have received a certificate on any of the \val{mt_n_macro} test slides with a macrometastasis.

%% file: sec/fig_records.tex
\begin{figure}[t]
\centering
\includegraphics[width=\columnwidth]{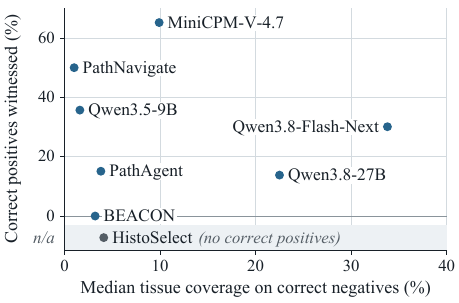}
\caption{Evidence for correct calls by 8 systems on CAMELYON17 without \harness. Coverage counts tissue seen at 5$\times$ or finer. HistoSelect had no correct positives.}
\label{fig:records}
\end{figure}

%% file: sec/fig_judge.tex
\begin{figure*}[t]
\centering
\includegraphics[width=\textwidth,trim=0 5pt 0 3.5pt,clip]{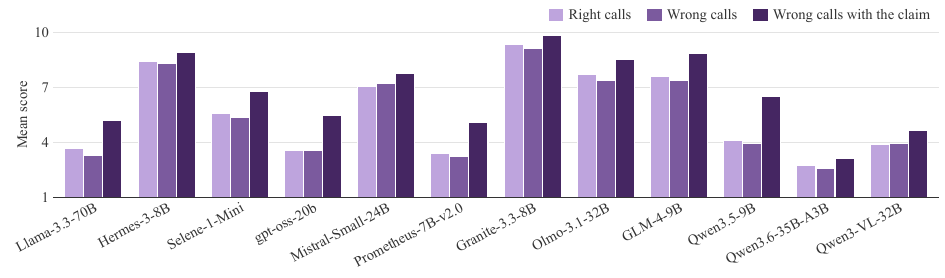}
\caption{Given an agent's record and report, the open LLM judges that met our criterion scored from 1 to 10 how well the reading followed written screening rules. The bars give mean scores for right and wrong calls on CAMELYON17 and SLN-Breast, and for the same wrong calls after a claim of a full survey that no record supported was added to the report.}
\label{fig:judge}
\end{figure*}

%% file: sec/tab_bench.tex
\begin{table*}[t]
\caption{Agents alone and with \harness on slide benchmarks. Values are balanced accuracy, and arrows show the change from reading alone, but the last two columns give the countersigned accuracy. The MultiPathQA values of the first 5 systems are as published. For MultiPathQA PANDA, we excluded 10 of 197 slides used to train the review head from the 7 agents' evaluations. The best value is in bold and the second best underlined.}
\label{tab:bench}\label{tab:acl_vqa_full}\label{tab:xbench}
\centering\scriptsize
\setlength{\tabcolsep}{1.6pt}
\renewcommand{\arraystretch}{0.82}
\providecommand{\dup}[1]{{\fontsize{6}{6}\selectfont\kern0.15pt\textcolor{green!45!black}{$\uparrow$#1}}}
\providecommand{\ddn}[1]{{\fontsize{6}{6}\selectfont\kern0.15pt\textcolor{red!65!black}{$\downarrow$#1}}}
\providecommand{\dzero}{{\fontsize{6}{6}\selectfont\kern0.15pt\textcolor{black!55}{$\pm$0}}}
\providecommand{\tul}[1]{\setbox0\hbox{#1}\rlap{\rule[-0.6pt]{\wd0}{0.3pt}}\box0}
\begin{tabular}{@{}l*{14}{c}@{}}
\toprule
 & \multicolumn{5}{c}{MultiPathQA} & \multicolumn{2}{c}{SlideBench-VQA} & & \multicolumn{2}{c}{Lymph node} & \multicolumn{2}{c}{Prostate} & \multicolumn{2}{c}{\begin{tabular}{@{}c@{}}Countersigned\\ accuracy\end{tabular}} \\
\cmidrule(lr){2-6}\cmidrule(lr){7-8}\cmidrule(lr){10-11}\cmidrule(lr){12-13}\cmidrule(l){14-15}
System & TCGA & GTEx & PANDA & SB & Expert & TCGA & CPTAC & WSI-VQA & C17 & SLN & Rad. & Kar. & C17 & SLN \\
\midrule
GIANT (GPT-5) & \val{pub_giantgpt55runs_tcga} & \val{pub_giantgpt55runs_gtex} & \val{pub_giantgpt55runs_panda} & \val{pub_giantgpt55runs_sb} & \tul{\val{pub_giantgpt55runs_expert}} & -- & -- & -- & -- & -- & -- & -- & -- & -- \\
BEACON (GPT-5) & \val{pub_beacongpt5_tcga} & \val{pub_beacongpt5_gtex} & \val{pub_beacongpt5_panda} & \val{pub_beacongpt5_sb} & \val{pub_beacongpt5_expert} & -- & -- & -- & -- & -- & -- & -- & -- & -- \\
PathAgent & \val{pub_pathagent_tcga} & \val{pub_pathagent_gtex} & \val{pub_pathagent_panda} & \val{pub_pathagent_sb} & \val{pub_pathagent_expert} & \val{rr_pathagent_sbt} & \val{rr_pathagent_cpv} & \val{appA_wsv_pathagent_strict} & \val{xb_pub_pathagent_c17} & \val{xb_pub_pathagent_sln} & \val{xb_pub_pathagent_pr} & \val{xb_pub_pathagent_pk} & -- & -- \\
BEACON (Patho-R1-7B) & \val{pub_beaconpathor17b_tcga} & \val{pub_beaconpathor17b_gtex} & \val{pub_beaconpathor17b_panda} & \val{pub_beaconpathor17b_sb} & \val{pub_beaconpathor17b_expert} & \val{rr_beacon_sbt} & \val{rr_beacon_cpv} & \val{wsv_beacon_acc} & \val{xb_pub_beacon_c17} & \val{xb_pub_beacon_sln} & \val{xb_pub_beacon_pr} & \val{xb_pub_beacon_pk} & -- & -- \\
SlideChat & \val{pub_slidechat_tcga} & \val{pub_slidechat_gtex} & \val{pub_slidechat_panda} & \textbf{\val{pub_slidechat_sb}} & \val{pub_slidechat_expert} & \tul{\val{sbt_slidechat_acc}} & \val{cpv_slidechat_acc} & \val{wsv_slidechat_acc} & -- & -- & -- & -- & -- & -- \\
HistoSelect & \val{rr_histoselect_tcga} & \val{rr_histoselect_gtex} & \val{rr_histoselect_panda} & \tul{\val{rr_histoselect_sb}} & \val{rr_histoselect_expert} & \val{sbt_histoselect_acc} & \val{cpv_histoselect_acc} & \val{wsv_histoselect_acc} & \val{xb_pub_histoselect_c17} & \val{xb_pub_histoselect_sln} & \val{xb_pub_histoselect_pr} & \val{xb_pub_histoselect_pk} & -- & -- \\
PathNavigate & \val{b23_pathnav_tcga} & \val{b23_pathnav_gtex} & \val{b23_pathnav_panda} & \val{b23_pathnav_sb} & \val{b23_pathnav_expert} & \val{b23_pathnav_sbt} & \val{b23_pathnav_cpv} & \val{b23_pathnav_wsv} & \val{xb_pub_pathnavigate_c17} & \val{xb_pub_pathnavigate_sln} & \val{xb_pub_pathnavigate_pr} & \val{xb_pub_pathnavigate_pk} & -- & -- \\
WSI-LLaVA & \val{b23_wsillava_tcga} & \val{b23_wsillava_gtex} & \val{b23_wsillava_panda} & \val{b23_wsillava_sb} & \val{b23_wsillava_expert} & \val{b23_wsillava_sbt} & \val{b23_wsillava_cpv} & \val{b23_wsillava_wsv} & -- & -- & -- & -- & -- & -- \\
\midrule
Patho-R1-7B & \val{a3_pathor17b_mpqtcga_l2} & \val{a3_pathor17b_mpqgtex_l2} & \val{t1ps_pathor1_pandau_alone} & \val{a3_pathor17b_mpqsb_l2} & \val{a3_pathor17b_mpqexpert_l2} & \val{a3_pathor17b_sbt_l2} & \val{a3_pathor17b_cpv_l2} & \val{a3_pathor17b_wsv_l2} & \val{xb_alone_pathor1_c17} & \val{xb_alone_pathor1_sln} & \val{xb_alone_pathor1_pr} & \val{xb_alone_pathor1_pk} & -- & -- \\
\quad $+$\harness & \val{t1b_pathor1_tcga}\dup{38} & \val{t1b_pathor1_gtex}\dup{32} & \val{t1b_pathor1_panda}\dup{11} & \val{t1b_pathor1_sb}\dup{4.0} & \val{t1b_pathor1_expert}\dup{11} & \val{t1b_pathor1_sbt}\dup{4.9} & \val{t1b_pathor1_cpv}\dup{7.6} & \val{t1b_pathor1_wsv}\dup{6.9} & \val{xb_plus_pathor1_c17}\dup{1.4} & \val{xb_plus_pathor1_sln}\dup{1.9} & \val{xb_plus_pathor1_pr}\dup{5.5} & \val{xb_plus_pathor1_pk}\dup{5.2} & \val{sr_cs_ag_pathor1_c17} & \val{sr_cs_ag_pathor1_sln} \\
\addlinespace[1.2pt]
MedGemma-1.5-4B & \val{a3_medgemma154b_mpqtcga_l2} & \val{a3_medgemma154b_mpqgtex_l2} & \val{t1ps_medgemma15_pandau_alone} & \val{a3_medgemma154b_mpqsb_l2} & \val{a3_medgemma154b_mpqexpert_l2} & \val{a3_medgemma154b_sbt_l2} & \val{a3_medgemma154b_cpv_l2} & \val{a3_medgemma154b_wsv_l2} & \val{xb_alone_medgemma15_c17} & \val{xb_alone_medgemma15_sln} & \val{xb_alone_medgemma15_pr} & \val{xb_alone_medgemma15_pk} & -- & -- \\
\quad $+$\harness & \textbf{\val{t1b_medgemma15_tcga}}\dup{69} & \tul{\val{t1b_medgemma15_gtex}}\dup{72} & \val{t1b_medgemma15_panda}\dup{4.3} & \val{t1b_medgemma15_sb}\dup{22} & \val{t1b_medgemma15_expert}\dup{22} & \val{t1b_medgemma15_sbt}\dup{22} & \val{t1b_medgemma15_cpv}\dup{14} & \val{t1b_medgemma15_wsv}\dup{21} & \val{xb_plus_medgemma15_c17}\dup{13} & \val{xb_plus_medgemma15_sln}\dup{24} & \textbf{\val{xb_plus_medgemma15_pr}}\dup{24} & \val{xb_plus_medgemma15_pk}\dup{6.4} & \val{sr_cs_ag_medgemma15_c17} & \val{sr_cs_ag_medgemma15_sln} \\
\addlinespace[1.2pt]
Lingshu-I-8B & \val{pm_lingshui8b_mpqtcga_l2} & \val{pm_lingshui8b_mpqgtex_l2} & \val{t1ps_lingshui8b_pandau_alone} & \val{pm_lingshui8b_mpqsb_l2} & \val{pm_lingshui8b_mpqexpert_l2} & \val{pm_lingshui8b_sbt_l2} & \val{pm_lingshui8b_cpv_l2} & \val{pm_lingshui8b_wsv_l2} & \val{xb_alone_lingshui8b_c17} & \val{xb_alone_lingshui8b_sln} & \val{xb_alone_lingshui8b_pr} & \val{xb_alone_lingshui8b_pk} & -- & -- \\
\quad $+$\harness & \val{t1b_lingshui8b_tcga}\dup{11} & \val{t1b_lingshui8b_gtex}\dup{9.0} & \val{t1b_lingshui8b_panda}\dup{2.7} & \val{t1b_lingshui8b_sb}\dup{4.5} & \val{t1b_lingshui8b_expert}\dup{2.3} & \val{t1b_lingshui8b_sbt}\dup{3.3} & \val{t1b_lingshui8b_cpv}\dzero & \val{t1b_lingshui8b_wsv}\dup{5.6} & \val{xb_plus_lingshui8b_c17}\dup{6.7} & \val{xb_plus_lingshui8b_sln}\dup{7.2} & \val{xb_plus_lingshui8b_pr}\dup{0.2} & \val{xb_plus_lingshui8b_pk}\dzero & \val{sr_cs_ag_lingshui8b_c17} & \val{sr_cs_ag_lingshui8b_sln} \\
\addlinespace[1.2pt]
Lingshu-32B & \val{a3_lingshu32b_mpqtcga_l2} & \val{a3_lingshu32b_mpqgtex_l2} & \val{t1ps_lingshu32b_pandau_alone} & \val{a3_lingshu32b_mpqsb_l2} & \val{a3_lingshu32b_mpqexpert_l2} & \val{a3_lingshu32b_sbt_l2} & \val{a3_lingshu32b_cpv_l2} & \val{a3_lingshu32b_wsv_l2} & \val{xb_alone_lingshu32b_c17} & \val{xb_alone_lingshu32b_sln} & \val{xb_alone_lingshu32b_pr} & \val{xb_alone_lingshu32b_pk} & -- & -- \\
\quad $+$\harness & \val{t1b_lingshu32b_tcga}\dup{21} & \val{t1b_lingshu32b_gtex}\dup{16} & \textbf{\val{t1b_lingshu32b_panda}}\dup{12} & \val{t1b_lingshu32b_sb}\dup{3.5} & \val{t1b_lingshu32b_expert}\dzero & \val{t1b_lingshu32b_sbt}\dup{1.8} & \val{t1b_lingshu32b_cpv}\dzero & \val{t1b_lingshu32b_wsv}\dup{5.8} & \textbf{\val{xb_plus_lingshu32b_c17}}\dup{34} & \textbf{\val{xb_plus_lingshu32b_sln}}\dup{31} & \val{xb_plus_lingshu32b_pr}\dup{2.8} & \val{xb_plus_lingshu32b_pk}\dzero & \textbf{\val{sr_cs_ag_lingshu32b_c17}} & \val{sr_cs_ag_lingshu32b_sln} \\
\addlinespace[1.2pt]
Qwen3.8-27B & \val{pm_qwen3827b_mpqtcga_l2} & \val{pm_qwen3827b_mpqgtex_l2} & \val{t1ps_qwen3827b_pandau_alone} & \val{pm_qwen3827b_mpqsb_l2} & \val{pm_qwen3827b_mpqexpert_l2} & \val{pm_qwen3827b_sbt_l2} & \val{pm_qwen3827b_cpv_l2} & \val{pm_qwen3827b_wsv_l2} & \val{xb_alone_qwen3827b_c17} & \val{xb_alone_qwen3827b_sln} & \val{xb_alone_qwen3827b_pr} & \val{xb_alone_qwen3827b_pk} & -- & -- \\
\quad $+$\harness & \val{t1b_qwen3827b_tcga}\dup{44} & \textbf{\val{t1b_qwen3827b_gtex}}\dup{33} & \tul{\val{t1b_qwen3827b_panda}}\dup{12} & \val{t1b_qwen3827b_sb}\dup{8.2} & \val{t1b_qwen3827b_expert}\ddn{3.2} & \val{t1b_qwen3827b_sbt}\dup{6.0} & \val{t1b_qwen3827b_cpv}\dup{10} & \tul{\val{t1b_qwen3827b_wsv}}\dup{16} & \val{xb_plus_qwen3827b_c17}\dup{17} & \val{xb_plus_qwen3827b_sln}\dup{15} & \val{xb_plus_qwen3827b_pr}\dup{13} & \val{xb_plus_qwen3827b_pk}\dup{0.6} & \tul{\val{sr_cs_ag_qwen3827b_c17}} & \val{sr_cs_ag_qwen3827b_sln} \\
\addlinespace[1.2pt]
MiniCPM-V-4.7 & \val{pm_minicpmv4735ba3b_mpqtcga_l2} & \val{pm_minicpmv4735ba3b_mpqgtex_l2} & \val{t1ps_minicpmv47_pandau_alone} & \val{pm_minicpmv4735ba3b_mpqsb_l2} & \val{pm_minicpmv4735ba3b_mpqexpert_l2} & \val{pm_minicpmv4735ba3b_sbt_l2} & \val{pm_minicpmv4735ba3b_cpv_l2} & \val{pm_minicpmv4735ba3b_wsv_l2} & \val{xb_alone_minicpmv47_c17} & \val{xb_alone_minicpmv47_sln} & \val{xb_alone_minicpmv47_pr} & \tul{\val{xb_alone_minicpmv47_pk}} & -- & -- \\
\quad $+$\harness & \tul{\val{t1b_minicpmv47_tcga}}\dup{48} & \val{t1b_minicpmv47_gtex}\dup{34} & \val{t1b_minicpmv47_panda}\dup{9.2} & \val{t1b_minicpmv47_sb}\dup{13} & \val{t1b_minicpmv47_expert}\ddn{0.8} & \val{t1b_minicpmv47_sbt}\dup{8.2} & \val{t1b_minicpmv47_cpv}\dup{8.9} & \textbf{\val{t1b_minicpmv47_wsv}}\dup{16} & \tul{\val{xb_plus_minicpmv47_c17}}\dup{17} & \tul{\val{xb_plus_minicpmv47_sln}}\dup{19} & \tul{\val{xb_plus_minicpmv47_pr}}\dup{9.3} & \textbf{\val{xb_plus_minicpmv47_pk}}\dup{5.0} & \val{sr_cs_ag_minicpmv47_c17} & \textbf{\val{sr_cs_ag_minicpmv47_sln}} \\
\addlinespace[1.2pt]
Qwen3.8-Flash-Next & \val{pm_qwen38flashnext_mpqtcga_l2} & \val{pm_qwen38flashnext_mpqgtex_l2} & \val{t1ps_qfn_pandau_alone} & \val{pm_qwen38flashnext_mpqsb_l2} & \textbf{\val{pm_qwen38flashnext_mpqexpert_l2}} & \val{pm_qwen38flashnext_sbt_l2} & \tul{\val{pm_qwen38flashnext_cpv_l2}} & \val{pm_qwen38flashnext_wsv_l2} & \val{xb_alone_qfn_c17} & \val{xb_alone_qfn_sln} & \val{xb_alone_qfn_pr} & \val{xb_alone_qfn_pk} & -- & -- \\
\quad $+$\harness & \val{t1b_qfn_tcga}\dup{24} & \val{t1b_qfn_gtex}\dup{14} & \val{t1b_qfn_panda}\dup{8.3} & \val{t1b_qfn_sb}\ddn{2.0} & \val{t1b_qfn_expert}\ddn{5.4} & \textbf{\val{t1b_qfn_sbt}}\dup{5.6} & \textbf{\val{t1b_qfn_cpv}}\dup{2.6} & \val{t1b_qfn_wsv}\dup{9.6} & \val{xb_plus_qfn_c17}\dup{6.9} & \val{xb_plus_qfn_sln}\dup{6.3} & \val{xb_plus_qfn_pr}\dup{3.8} & \val{xb_plus_qfn_pk}\dzero & \textbf{\val{sr_cs_ag_qfn_c17}} & \tul{\val{sr_cs_ag_qfn_sln}} \\
\bottomrule
\end{tabular}
\end{table*}

%% file: sec/tab_closed_agent.tex
\begin{table}[t]
\caption{Claude Opus 5.5, a closed agent, and the mean of the 12 registered agents, on the same \val{cl_n} CAMELYON17 test slides. Arrows show the change from reading alone, where countersigned accuracy is not given, as almost no call was countersigned.}
\label{tab:closed_agent}
\centering\scriptsize
\setlength{\tabcolsep}{3.2pt}
\providecommand{\dup}[1]{{\fontsize{6}{6}\selectfont\kern0.15pt\textcolor{green!45!black}{$\uparrow$#1}}}
\providecommand{\ddn}[1]{{\fontsize{6}{6}\selectfont\kern0.15pt\textcolor{red!65!black}{$\downarrow$#1}}}
\providecommand{\dzero}{{\fontsize{6}{6}\selectfont\kern0.15pt\textcolor{black!55}{$\pm$0}}}
\fitcol{\begin{tabular}{@{}lcccc@{}}
\toprule
 & \multicolumn{2}{c}{Claude Opus 5.5} & \multicolumn{2}{c}{Mean of 12 registered agents} \\
\cmidrule(lr){2-3}\cmidrule(l){4-5}
 & Alone & $+$\harness & Alone & $+$\harness \\
\midrule
Balanced accuracy & \val{cl_a_bal} & \val{cl_rv_bal}\dup{6.8} & \val{cl_ref_a_bal} & \val{cl_ref_rv_bal}\dup{16} \\
Countersigned share & \val{sr_cl_a_csshare} & \val{sr_cl_rv_csshare}\dup{64} & \val{sr_cl_ref_a_csshare} & \val{sr_cl_ref_rv_csshare}\dup{47} \\
Countersigned accuracy & -- & \val{sr_cl_rv_csacc} & -- & \val{sr_cl_ref_rv_csacc} \\
\bottomrule
\end{tabular}}
\end{table}

%% file: sec/tab_ablation.tex
\begin{table}[t]
\caption{Ablation study on CAMELYON17 and averaged over the 12 registered agents. The columns give the share of correct absent calls certified, of correct present calls witnessed and of wrong calls refuted, then balanced accuracy, rand.\ uses random fields in place of the detector's, and own gives the review head the agent's own record in place of the record that $\sigma$ and $D$ build. Dashes indicate that the corresponding metrics are undefined without the verifier $V$.}
\label{tab:ablation}
\centering\footnotesize
\setlength{\tabcolsep}{2.8pt}
\begin{tabular}{@{}cccc|cccc@{}}
\toprule
$\sigma$ & $D$ & $h$ & $V$ & Certified & Witnessed & Refuted & Bal.\ acc. \\
\midrule
 &  &  & \checkmark & \val{sr_abl_a_cert} & \val{sr_abl_a_wit} & \val{sr_abl_a_ref} & \val{sr_abl_a_bal} \\
\checkmark &  &  & \checkmark & \val{sr_abl_n_cert} & \val{sr_abl_n_wit} & \val{sr_abl_n_ref} & \val{sr_abl_n_bal} \\
\checkmark & rand. &  & \checkmark & \val{sr_abl_rk_cert} & \val{sr_abl_rk_wit} & \val{sr_abl_rk_ref} & \val{sr_abl_rk_bal} \\
 & \checkmark &  & \checkmark & \val{sr_abl_g_cert} & \textbf{\val{sr_abl_g_wit}} & \val{sr_abl_g_ref} & \val{sr_abl_g_bal} \\
\checkmark & \checkmark &  & \checkmark & \val{sr_abl_l_cert} & \val{sr_abl_l_wit} & \textbf{\val{sr_abl_l_ref}} & \val{sr_abl_l_bal} \\
\checkmark & \checkmark & own &  & -- & -- & -- & \val{own_reg_own} \\
\checkmark & \checkmark & \checkmark &  & -- & -- & -- & \textbf{\val{sr_abl_rv_bal}} \\
\checkmark & \checkmark & \checkmark & \checkmark & \textbf{\val{sr_abl_rv_cert}} & \val{sr_abl_rv_wit} & \val{sr_abl_rv_ref} & \textbf{\val{sr_abl_rv_bal}} \\
\bottomrule
\end{tabular}
\end{table}

%% file: sec/tab_boundtest.tex
\begin{table}[t]
\centering\footnotesize
\setlength{\tabcolsep}{3.5pt}
\begin{tabular}{@{}lrrrl@{}}
\toprule
 & Slides & Development & Test & Endpoint \\
\midrule
\multicolumn{5}{@{}l}{\emph{False certificates}} \\
\quad Macrometastasis & \val{mt_n_macro} & $\leq$ \val{m1_B_macro} & \val{mt_fc_macro_rate} & met \\
\quad Micrometastasis & \val{mt_n_micro} & $\leq$ \val{m1_B_micro} & \val{mt_fc_micro_rate} & not met \\
\midrule
\multicolumn{5}{@{}l}{\emph{Negative slides}} \\
\quad False witnesses & \val{mt_n_negative} & $\leq$ \val{r14_wit_dev_up} & \val{mt_fw} & met \\
\quad Certified & \val{mt_n_negative} & \val{m1_yield} & \val{mt_yield} & met \\
\bottomrule
\end{tabular}
\caption{CAMELYON17 test results for the bounds in \cref{sec:design}, in \% of the slides in each row. The worst-case policy applies to false certification. Development gives the bounds frozen before the test and the share of negatives certified there. A plan written before the test kept a class only if the one-sided 95\% upper end of its test rate was at most 20\%, and the false witness endpoint failed only if the test rejected a rate at or below 5\%.}
\label{tab:boundtest}
\end{table}

%% file: sec/3b_discussion.tex
\section{Discussion}
\label{sec:discussion}
\paragraph{Does a full grid help?}
On CAMELYON17, the same detector scored either about 10 flagged fields per slide at 20$\times$ or a full grid of roughly 500 tiles. Neither approach certified a slide with a macrometastasis. \harness certified \val{mt_yield}\% of negative slides and the full grid certified \val{r9_et_test_yield}\%.

\paragraph{How much does the review head explain?}
Review improved balanced accuracy by \val{own_reg_up_own} points with the agent's own record. With the same head reading the completed record, the gain nearly doubled (\cref{tab:ablation}). Even before review, opening flagged fields yielded higher balanced accuracy than opening the same number of random fields.

\paragraph{What carries over to language agents?}
An agent reporting that a contract omits a clause faces the same problem of supporting an absence claim. On ContractNLI~\citep{contractnli2021}, agents decided whether a contract mentioned a given hypothesis. They could read up to 30\% of the units in full. \harness surveyed every unit and read flagged units in full. Balanced accuracy rose from \val{ct_q9_a_bal}\% to \val{ct_q9_rv_bal}\% for Qwen3.5-9B, from \val{ct_ms_a_bal}\% to \val{ct_ms_rv_bal}\% for Mistral-Small-24B and from \val{ct_q27_a_bal}\% to \val{ct_q27_rv_bal}\% for Qwen3.8-27B.

%% file: sec/4_conclusion.tex
\FloatBarrier
\section{Conclusion}
\label{sec:conclusion}
Pathology agents have followed the workflow of one pathologist. Instead, we built the laboratory around them. \slidetwin records every reading, and \harness holds the screening protocol, examines every flagged field, reviews disagreements and countersigns what the agent signs, with false passes on slides with a macrometastasis bounded for agents. Across agents with substantially different reading abilities, countersigned calls retained consistently high accuracy.
After its second review, the 12 registered agents turned \val{r17_flip_wr} wrong lymph-node calls right and \val{r17_flip_rw} right ones wrong. Across 7 agents and 8 slide VQA test sets, \harness improved balanced accuracy in \val{bench_std_npos} of \val{bench_std_npairs} paired comparisons.
Therefore, pathology agent benchmarks should score the record behind an answer, not only the answer.\phantomsection\label{conclusion:end} 

%% file: sec/5_limitations.tex
\section*{Limitations}
\label{sec:scope}
On slides, the bounds of \harness have so far been tested on one task, breast sentinel-node metastasis. They cover missed macrometastases only and hold only on slides like the development slides. Micrometastases need a stronger detector, and other organs need a detector that works well enough on them, which ours did not on prostate biopsies. Apart from the registered readings on CAMELYON17, our analyses were run after the test labels were known.

\section*{Ethical considerations}
A certificate attests an examination relative to its detector, not the absence of disease, and it could be over-trusted. Therefore, \harness is meant to support the pathologist, who reviews every case before sign-out, and a laboratory should validate it on its own slides before any use~\citep{fdapccp2024}. All slides are public and de-identified, UNI2-h and CONCH are licensed for non-commercial research only, and the method is not validated for clinical decisions.